\documentclass{ceurart}

\usepackage{listings}
\begin{document}

\copyrightyear{2026}

\copyrightclause{Copyright for this paper by its authors. Use permitted under Creative Commons License Attribution 4.0 International (CC BY 4.0).}
\conference{The 3rd Solid Symposium Poster Session, co-located with the 4th Solid Symposium, April 30 - May 01 2026, London, UK}

\title{Preserving Data Sovereignty in Federated Chatbot Architectures Using Solid}

\author[1]{Vanessa Frohn}[%
orcid=0000-0003-0558-1695,
email=vfrohn@uni-wuppertal.de,
url=https://www.tmdt.uni-wuppertal.de/de/lehrstuhl/mitarbeiterinnen/vanessa-frohn/,
]
\cormark[1]

\address[1]{Institute for Technologies and Management of Digital Transformation, University of Wuppertal, Germany}
% \address[2]{Joint Institute for Nuclear Research, 6 Joliot-Curie, Dubna, Moscow region, 141980, Russian Federation}

\author[1]{Florian Hölken}[%
% degree=Dr.-Ing.,
orcid=0009-0002-5191-901X,
url=https://www.tmdt.uni-wuppertal.de/de/lehrstuhl/mitarbeiterinnen/florian-hoelken/,
]

\author[1]{André Pomp}[%
% degree=Dr.-Ing.,
orcid=0000-0003-0111-1813,
url=https://www.tmdt.uni-wuppertal.de/de/lehrstuhl/mitarbeiterinnen/dr-ing-andre-pomp/,
]
% \address[3]{Vrije Universiteit Amsterdam, De Boelelaan 1105, 1081 HV Amsterdam, The Netherlands}

% \author[1]{Tobias Meisen}[%
% prefix=Prof.,
% degree=Dr.-Ing.,
% orcid=0000-0002-1969-559X,
% email=meisen@uni-wuppertal.de,
% url=https://www.tmdt.uni-wuppertal.de/de/lehrstuhl/mitarbeiterinnen/prof-dr-ing-tobias-meisen/,
% ]

\cortext[1]{Corresponding author.}

\begin{abstract}
Conversational agents based on LLMs are increasingly used as interfaces to organizational knowledge. In many deployments, however, such architectures rely on centralized data repositories, creating a tension between technical convenience and data sovereignty, particularly in federated organizational settings, where knowledge is inherently distributed across organizational units and governed by fine-grained access rights.

This paper presents a decentralized chatbot architecture based on Solid that preserves data sovereignty while enabling retrieval-augmented conversational access to federal distributed knowledge while preserving data sovereignty. Each organizational unit maintains control over its data through Solid Pods, while the chatbot operates as an authorized client that dynamically retrieves only those resources for which a user is permitted access. Solid’s access control and revocation mechanisms are enforced at query time, ensuring that authorization and revocation access remains aligned with organizational governance structures without requiring permanent data centralization.

We describe the architectural design and discuss the resulting trade-offs between decentralization, performance, and operational complexity. To demonstrate feasibility, we implement a functional prototype with different Solid Pods representing distinct organizational units. The prototype shows that Solid can serve as a practical socio-technical infrastructure for conversational access to federated knowledge.
\end{abstract}

\begin{keywords}
   Solid \sep
   LLM \sep
   RAG
\end{keywords}

\maketitle

\section{Introduction}

As the volume of organizational data continues to grow, its lack of structured and semantically aligned organization increasingly hinders effective information access~\cite{chandra2025_ReviewOntologyDrivenBig}. At the same time, conversational agents based on Large Language Models (LLMs) have become a dominant interface for communication about extensive data repositories. In many current deployments, these agents rely on centralized data repositories, typically a single document store together with a corresponding vector database, to provide unified access to organizational knowledge~\cite{oche2025_SystematicReviewKey}. While technically convenient, this approach introduces a fundamental tension between centralized access and data sovereignty.

This tension becomes particularly apparent in federated organizations, where knowledge is distributed across organizational levels and governed according to organizational responsibilities.
For instance, many associations in Germany are organized as federated structures consisting of a federal umbrella organization (Bundesverband) and multiple state-level associations (Landesverbände). Federal-level knowledge typically covers cross-cutting topics such as organizational guidelines, digitalization initiatives, or general policy positions, while state-level knowledge includes region-specific legal frameworks, regulations, and localized campaigns. Any conversational access mechanism must therefore respect organizational autonomy, enforce selective access rights, and avoid forcing the permanent centralization of locally governed knowledge.
Nevertheless, conventional chatbot architectures implicitly require such distributed information to be centralized in order to be usable~\cite{akkiraju_FACTSBuildingRetrieval}.

While such organizations could in principle deploy separate chatbots for each organizational unit, this would fragment access to knowledge and impose unnecessary cognitive and administrative overhead on users. An integrated conversational interface is therefore preferable, provided that it can respect existing organizational boundaries and access rights.

We argue that this architectural mismatch is not primarily a technical limitation, but an organizational one. Access control mechanisms already enforce a decentralized knowledge structure, however, existing chatbot architectures fail to reflect this structure at the data level. To address this gap, we propose an architecture based on Solid Pods, which allows knowledge to remain under the control of individual associations while still being accessible to a chatbot in a controlled and authorized manner. In doing so, Solid enables an architectural alignment between organizational structure, access rights, and conversational information access.

In this work, we first
outline relevant theoretical and technical background (Section~\ref{sec:relatedwork}).
Building on these foundations, we propose a decentralized chatbot architecture based on Solid (Section~\ref{sec:implement}).
Finally, we discuss limitations and open challenges and conclude with an outlook on future work (Section~\ref{sec:conclusion}).

\section{Related Work}
\label{sec:relatedwork}

% Solid is an open standard for decentralized dataspaces that emphasizes data sovereignty and user-controlled access to information. Its core building blocks are Solid Pods, which store data under the exclusive control of the Solid Pod owner. Access to Solid Pod resources can be granted selectively to other individuals or organizations, without transferring ownership of the data itself. As a result, data consumers obtain only the right to access specific resources, and these rights can be revoked at any time. This design ensures that data remains decentralized and under the continuous control of its original owner.
% Access control in Solid is commonly realized through Web Access Control (WAC), which allows authorization rules to be attached directly to individual resources within a Solid Pod. This enables fine-grained, resource-level access control and supports dynamic changes in authorization, such as revocation or restriction of previously granted permissions.

Recent advances in Retrieval-Augmented Generation (RAG) have enabled LLMs to access external knowledge bases at inference time, rather than relying solely on parametric knowledge \cite{lewis2021_RetrievalAugmentedGenerationKnowledgeIntensive}. Building on this paradigm, several works have proposed federated or decentralized variants of RAG, including approaches such as FedRAG \cite{fajardo2025_FedRAGFrameworkFineTuning}, which aim to preserve data privacy by avoiding the direct exposure of raw data. However, these approaches typically rely on model fine-tuning or aggregated representations of distributed knowledge. As a result, enforcing fine-grained, document-level access control and fully revoking access once knowledge has been integrated into the system remains challenging.

In parallel, recent work has begun to explore the integration of LLMs with Solid-based data infrastructures~\cite{ragab2024_UnlockingPotentialHealth,werbrouck2024_ConSolidFederatedEcosystem}. These approaches leverage Solid Pods as decentralized knowledge sources for language-based interaction and demonstrate the general feasibility of combining Solid and LLMs. However, existing work in this area primarily focuses on interaction mechanisms or proof-of-concept implementations, and pays limited attention to the architectural implications of conversational access in federated organizational settings~\cite{adi2025_DecentralizedGenerativeAI}.

In contrast, our work brings these two lines of research together by proposing a RAG chatbot architecture that explicitly aligns Solid’s access control and revocation semantics with federated organizational structures. Rather than embedding knowledge into LLM parameters or relying on aggregated representations, the proposed approach maintains a clear separation between LLM and organizational knowledge, enabling conversational access while preserving organizational autonomy and governance boundaries.

\section{Architecture \& Requirements}
\label{sec:implement}
We propose a decentralized chatbot architecture based on Solid, in which each organizational unit operates its own Solid Pod. Each Solid Pod stores documents under the authority of the respective organizational unit and exposes them exclusively through explicitly granted access rights.

\paragraph{Requirements.}
The proposed architecture is designed to meet three core requirements common to federated organizational settings.

First, all organizational units, including both the federal umbrella organization and the state-level associations, must retain autonomy over their data. Knowledge should remain under the control of the organizational unit responsible for its creation and maintenance, with no permanent data transfer or replication to a central system. Access is granted solely in the form of consent for chatbot-based usage.

Second, the chatbot itself must not retain or persist organizational knowledge as raw data. It should obtain only selective, authorized access to the information required to answer a specific query.

Third, the solution must impose minimal administrative overhead on all organizational units, as they typically lack the resources to maintain complex technical infrastructures.

Taken together, these requirements reveal a fundamental mismatch with conventional centralized RAG architectures. While such systems assume the consolidation of all relevant documents into a single data and vector store, federated organizational settings demand a decentralized architecture in which organizational boundaries and access rights are reflected directly at the data level.

\paragraph{Architecture.}
The chatbot is implemented as a centralized application operated by a service provider. Importantly, the chatbot does not act as a data owner. Instead, it functions as an authorized client that dynamically accesses distributed knowledge sources hosted in Solid Pods.

Users authenticate to the chatbot using their Solid identity. Access control is enforced through Solid’s Web Access Control (WAC) mechanism\footnote{https://solidproject.org/TR/wac}, which allows Solid Pod owners to define fine-grained authorization rules at the level of individual resources~\cite{macdonald_EscapingIdentityProviders}. Depending on these rules, documents may be publicly accessible or restricted to specific users or groups. The chatbot itself adheres to these mechanisms and can only access resources for which the requesting user is authorized.

In practice, authorization rules are typically defined based on organizational roles and group membership rather than individual users. For example, members of a state-level association may be granted access to state-specific resources, while employees of the federal umbrella organization may additionally access internal federal-level knowledge. These role-based policies are enforced through Solid’s access control mechanisms after authentication and are transparently respected by the chatbot during retrieval. Once authorization has been established at the resource level, the challenge becomes enabling efficient retrieval across distributed knowledge sources without violating these access constraints.

The chatbot follows a RAG paradigm and consists of an LLM and a vector database. Rather than maintaining persistent copies of organizational documents, data stored in Solid Pods is embedded into a shared vector space. Each embedding is explicitly linked, via metadata, to its originating Solid Pod and resource. While embeddings are non-invertible representations and do not allow lossless reconstruction of the original documents, they may still encode semantic information~\cite{mao2025_PrivacyPreservingFederatedEmbedding}. For this reason, embeddings are treated as access-controlled artifacts rather than as anonymized data.

\begin{figure}
    \centering
    \includegraphics[width=0.75\linewidth]{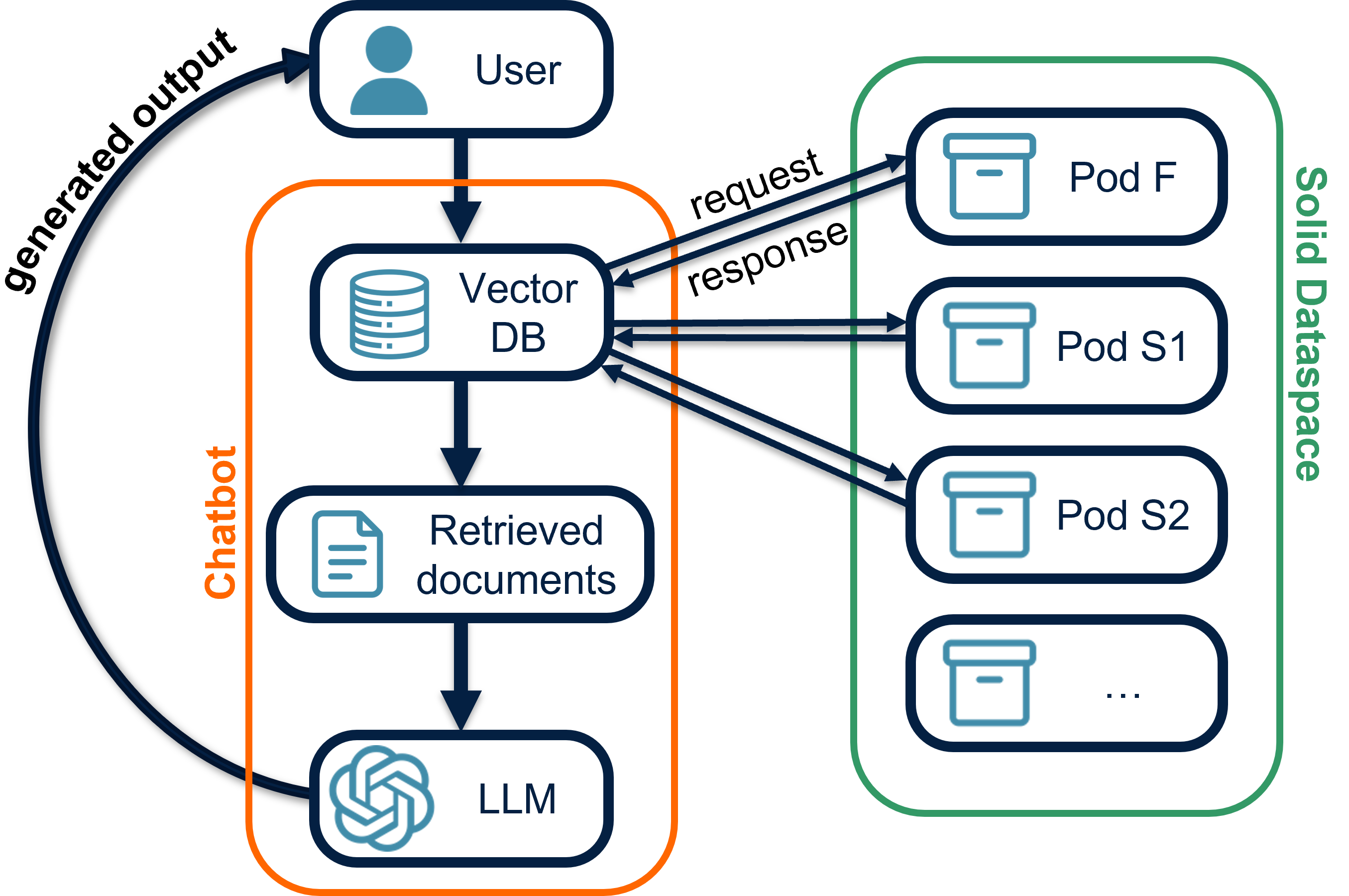}
    \caption{Schematics of the architecture of a chatbot using Solid Pods from the federal umbrella organization (F) and the state-level associations (S1, S2, ...).}
    \label{fig:solid-rag}
\end{figure}

As illustrated in Figure~\ref{fig:solid-rag}, a user submits a query after authentication. The chatbot evaluates the user’s access rights by consulting the relevant Solid Pods. Retrieval from the vector database is then restricted to embeddings associated with resources for which the user holds valid authorization. The LLM generates a response solely based on this filtered retrieval set.

To support dynamic changes in data and authorization, an auxiliary monitoring service tracks updates to Solid Pod resources and access control rules in a predefined time interval. If documents are modified, removed, or access rights are revoked, the corresponding embeddings are invalidated or excluded from retrieval. As a result, such data is excluded from subsequent retrieval without requiring manual intervention. This ensures that changes in data availability and authorization are immediately reflected in the chatbot’s behavior, thereby preserving the data sovereignty guarantees of Solid.

In practice, organizational knowledge is predominantly stored in unstructured or semi-structured formats, such as PDF and Word documents, containing guidelines, checklists, instructions, and frequently asked questions. These documents remain in their original formats within the respective Solid Pods and can be used directly for embedding-based retrieval. This allows organizations to continue using existing document management practices without introducing additional administrative burden.

\section{Conclusion \& Discussion}
\label{sec:conclusion}
This paper presented a decentralized chatbot architecture based on Solid that preserves data sovereignty in federated organizational settings. Using a representative federated association scenario, we discussed how Solid Pods can be employed to align conversational access to knowledge with existing organizational structures and access rights. The number of participating organizational units makes the scenario sufficiently contained for practical experimentation, while still being representative of real-world federated organizations. At this scale, the proposed chatbot architecture exhibits stable behavior with respect to authorization handling, retrieval, and response generation, indicating its practical feasibility in non-trivial federated settings.

To substantiate the conceptual architecture, we implemented a functional prototype of the proposed system. The prototype instantiates the architecture with multiple Solid Pods representing distinct organizational units and integrates authentication, access control, embedding-based retrieval, and response generation. In this configuration, the chatbot successfully enforces fine-grained access restrictions at query time and reflects dynamic changes in authorization and content availability. The prototype demonstrates that the architectural principles outlined in this paper can be realized using existing Solid and RAG technologies.

The proposed architecture offers several advantages over conventional centralized chatbot deployments. Most notably, it avoids forced data centralization and preserves fine-grained access control at the level of individual documents. Knowledge remains under the authority of the respective organizational unit and can be modified or withdrawn at any time. In this way, the architecture mirrors the organizational structure of federated organizational settings and aligns technical data access with existing governance and responsibility boundaries. Such structures are common among professional associations, chambers, and non-profit umbrella organizations in Germany and beyond.

At the same time, the approach entails several limitations.
In the current architecture, embeddings are linked directly to Solid Pod resources via explicit metadata. An alternative or complementary extension of the proposed architecture would be to introduce a semantic data catalogue that exposes references to available resources together with their access conditions as proposed by Hölken et al.~\cite{Hoelken2025SemanticDataCatalog}. Such a catalogue could enable more flexible discovery of knowledge sources and support user-driven data selection. We leave the design and evaluation of such mechanisms to future work.
While the underlying data remains decentralized, the vector database constitutes a centralized component of the system. A fully decentralized alternative, such as constructing a user-specific vector space upon each login or query, would significantly degrade performance and introduce additional complexity. The proposed filtering-based approach represents a pragmatic trade-off: it preserves data integrity and revocation semantics while accepting a limited degree of infrastructural centralization.

More generally, this trade-off highlights an important socio-technical characteristic of Solid. Solid does not mandate full decentralization of all system components. Rather, it enables decentralized data ownership and governance within heterogeneous architectures. In this sense, Solid functions as a socio-technical infrastructure that allows organizational autonomy and technical scalability to be balanced, rather than enforced uniformly.

Beyond the presented scenario, the proposed architecture serves as a blueprint for conversational access to decentralized knowledge in any multi-level organization. Future work will focus on evaluating the approach along multiple dimensions. These include technical performance metrics such as query latency, retrieval time, and authorization overhead, as well as qualitative assessments of usability and trust through user studies with domain experts. In addition, we plan to investigate scalability aspects, including the impact of increasing the number of Solid Pods and documents, and the operational effort required to onboard new organizations into Solid.

An additional direction for future work is the further decentralization of the retrieval infrastructure itself, for example by maintaining vector indexes within individual Solid Pods rather than in a shared vector database. While such an approach could strengthen decentralization guarantees, it would require new mechanisms for federated retrieval, result aggregation, and ranking across distributed indexes. Exploring these trade-offs remains an open research challenge.

%% The declaration on generative AI comes in effect
%% https://ceur-ws.org/GenAI/Policy.html
\section*{Declaration on Generative AI}
During the preparation of this work, the author(s) used ChatGPT-5 and DeepL in order to: Grammar, text reformulation and spelling check. After using these tool(s)/service(s), the author(s) reviewed and edited the content as needed and take(s) full responsibility for the publication’s content. 

%%
%% Define the bibliography file to be used
\bibliography{MyLibrary}

@article{adi2025_DecentralizedGenerativeAI,
  title = {Decentralized {{Generative AI Framework}} with {{Solid}}},
  author = {Adi, Ahmad Cahyono and Anggita, Dhea and Kurniawan, Kabul},
  year = 2025,
  langid = {english}
}

@article{akkiraju_FACTSBuildingRetrieval,
  title = {{{FACTS About Building Retrieval Augmented Generation-based Chatbots}}},
  author = {Akkiraju, Rama and Xu, Anbang and Bora, Deepak and Yu, Tan and An, Lu and Seth, Vishal and Shukla, Aaditya and Mehta, Hridhay and Jha, Ashwin and Raj, Prithvi and Balasubramanian, Abhinav and Maram, Murali and Muthusamy, Guru and Annepally, Shivakesh Reddy and Knowles, Sidney and Du, Min and Burnett, Nick and Javiya, Sean and Marannan, Ashok and Kumari, Mamta and Jha, Surbhi and Dereszenski, Ethan and Chakraborty, Anupam and Terfai, Amina and Surya, Anoop and Mercer, Tracey and Thanigachalam, Vinodh Kumar and Bar, Tamar and Krishnan, Sanjana and Jaksic, Jasmine and Algarici, Nave and Liberman, Jacob and Conway, Joey and Nayyar, Sonu and Boitano, Justin},
  langid = {english}
}

@misc{chandra2025_ReviewOntologyDrivenBig,
  title = {A {{Review}} of {{Ontology-Driven Big Data Analytics}} in {{Healthcare}}: {{Challenges}}, {{Tools}}, and {{Applications}}},
  shorttitle = {A {{Review}} of {{Ontology-Driven Big Data Analytics}} in {{Healthcare}}},
  author = {Chandra, Ritesh and Agarwal, Sonali and Singh, Navjot and Tiwari, Sadhana},
  year = 2025,
  month = oct,
  journal = {arXiv.org},
  urldate = {2026-02-13},
  howpublished = {https://arxiv.org/abs/2510.05738v1},
  langid = {english}
}

@misc{fajardo2025_FedRAGFrameworkFineTuning,
  title = {{{FedRAG}}: {{A Framework}} for {{Fine-Tuning Retrieval-Augmented Generation Systems}}},
  shorttitle = {{{FedRAG}}},
  author = {Fajardo, Val Andrei and Emerson, David B. and Singh, Amandeep and Chatrath, Veronica and Lotif, Marcelo and Theja, Ravi and Cheung, Alex and Matsubi, Izuki},
  year = 2025,
  month = jun,
  number = {arXiv:2506.09200},
  eprint = {2506.09200},
  primaryclass = {cs},
  publisher = {arXiv},
  doi = {10.48550/arXiv.2506.09200},
  urldate = {2026-02-04},
  archiveprefix = {arXiv}
}

@misc{lewis2021_RetrievalAugmentedGenerationKnowledgeIntensive,
  title = {Retrieval-{{Augmented Generation}} for {{Knowledge-Intensive NLP Tasks}}},
  author = {Lewis, Patrick and Perez, Ethan and Piktus, Aleksandra and Petroni, Fabio and Karpukhin, Vladimir and Goyal, Naman and K{\"u}ttler, Heinrich and Lewis, Mike and Yih, Wen-tau and Rockt{\"a}schel, Tim and Riedel, Sebastian and Kiela, Douwe},
  year = 2021,
  month = apr,
  number = {arXiv:2005.11401},
  eprint = {2005.11401},
  primaryclass = {cs},
  publisher = {arXiv},
  doi = {10.48550/arXiv.2005.11401},
  urldate = {2026-01-05},
  archiveprefix = {arXiv}
}

@article{macdonald_EscapingIdentityProviders,
  title = {Escaping from {{Identity Providers}}: {{Protecting Privacy}} with {{Verifiable Credentials}} in {{Community Solid Server}}},
  author = {Macdonald, Ben and Horne, Ross and Boi, Biagio},
  langid = {english}
}

@misc{mao2025_PrivacyPreservingFederatedEmbedding,
  title = {Privacy-{{Preserving Federated Embedding Learning}} for {{Localized Retrieval-Augmented Generation}}},
  author = {Mao, Qianren and Zhang, Qili and Hao, Hanwen and Han, Zhentao and Xu, Runhua and Jiang, Weifeng and Hu, Qi and Chen, Zhijun and Zhou, Tyler and Li, Bo and Song, Yangqiu and Dong, Jin and Li, Jianxin and Yu, Philip S.},
  year = 2025,
  month = apr,
  number = {arXiv:2504.19101},
  eprint = {2504.19101},
  primaryclass = {cs},
  publisher = {arXiv},
  doi = {10.48550/arXiv.2504.19101},
  urldate = {2026-02-10},
  archiveprefix = {arXiv}
}

@misc{oche2025_SystematicReviewKey,
  title = {A {{Systematic Review}} of {{Key Retrieval-Augmented Generation}} ({{RAG}}) {{Systems}}: {{Progress}}, {{Gaps}}, and {{Future Directions}}},
  shorttitle = {A {{Systematic Review}} of {{Key Retrieval-Augmented Generation}} ({{RAG}}) {{Systems}}},
  author = {Oche, Agada Joseph and Folashade, Ademola Glory and Ghosal, Tirthankar and Biswas, Arpan},
  year = 2025,
  publisher = {arXiv},
  doi = {10.48550/ARXIV.2507.18910},
  urldate = {2026-02-13},
  copyright = {Creative Commons Attribution 4.0 International},
  langid = {english}
}

@inproceedings{ragab2024_UnlockingPotentialHealth,
  title = {Unlocking the {{Potential}} of {{Health Data}} with {{Decentralised Search}} in {{Personal Health Datastores}}},
  booktitle = {Companion {{Proceedings}} of the {{ACM Web Conference}} 2024},
  author = {Ragab, Mohamed and Savateev, Yury and Oliver, Helen and Tiropanis, Thanassis and Poulovassilis, Alexandra and Chapman, Adriane and Roussos, George},
  year = 2024,
  month = may,
  series = {{{WWW}} '24},
  pages = {1154--1157},
  publisher = {Association for Computing Machinery},
  address = {New York, NY, USA},
  doi = {10.1145/3589335.3651454},
  urldate = {2026-02-10},
  isbn = {979-8-4007-0172-6}
}

@article{werbrouck2024_ConSolidFederatedEcosystem,
  title = {{{ConSolid}}: {{A}} Federated Ecosystem for Heterogeneous Multi-Stakeholder Projects},
  shorttitle = {{{ConSolid}}},
  author = {Werbrouck, Jeroen and Pauwels, Pieter and Beetz, Jakob and Verborgh, Ruben and Mannens, Erik},
  year = 2024,
  month = apr,
  journal = {Semantic Web},
  volume = {15},
  number = {2},
  pages = {429--460},
  publisher = {SAGE Publications},
  issn = {1570-0844},
  doi = {10.3233/SW-233396},
  urldate = {2026-02-10},
  langid = {english}
}

@inproceedings{Hoelken2025SemanticDataCatalog,
author = {Hölken, Florian and Paulus, Alexander and Meisen, Tobias and Pomp, André},
title = {Bridging the Discovery Gap in Solid Dataspaces with a Semantic Data Catalog},
booktitle = {Proceedings of the 2nd Solid Symposium Poster Session, co-located with the 3rd Solid Symposium},
year = {2025},
address = {Leiden, Netherlands},
month = {April 24--25},
note = {Accepted at the 2nd Solid Symposium Poster Session (2025); publication forthcoming},
}

% \appendix


% The sources for the ceur-art style are available via
% \begin{itemize}
% \item \href{https://github.com/yamadharma/ceurart}{GitHub},
% % \item \href{https://www.overleaf.com/project/5e76702c4acae70001d3bc87}{Overleaf},
% \item
%   \href{https://www.overleaf.com/latex/templates/template-for-submissions-to-ceur-workshop-proceedings-ceur-ws-dot-org/pkfscdkgkhcq}{Overleaf
%     template}.
% \end{itemize}

\end{document}